%% file: main.tex
\documentclass[letterpaper,journal]{IEEEtran}

\usepackage{amsmath,amsfonts}
\usepackage{algorithmic}
\usepackage{array}
\usepackage[caption=false,font=normalsize,labelfont=sf,textfont=sf]{subfig}
\usepackage{textcomp}
\usepackage{stfloats}
\usepackage{url}
\usepackage{verbatim}
\usepackage{graphicx}
\usepackage{cite}
\def\BibTeX{{\rm B\kern-.05em{\sc i\kern-.025em b}\kern-.08em
    T\kern-.1667em\lower.7ex\hbox{E}\kern-.125emX}}
\usepackage[dvipsnames,table,xcdraw]{xcolor}

\usepackage{booktabs}
\usepackage{multirow}
\usepackage{makecell}
\usepackage{siunitx}
\definecolor{lowgray}{gray}{0.94}
\definecolor{oursgray}{gray}{0.86}
\definecolor{citationblue}{RGB}{0,112,243}
\newcolumntype{G}{>{\columncolor{lowgray}}S}
\newcolumntype{O}{>{\columncolor{oursgray}\centering\arraybackslash}c}

\newsavebox{\compacttablebox}
\newlength{\compacttablewidth}
\newcommand{\compacttable}[2]{%
    \begingroup
    \footnotesize
    \sbox{\compacttablebox}{#2}%
    \setlength{\compacttablewidth}{0.95\wd\compacttablebox}%
    \ifdim\compacttablewidth>#1\relax
        \setlength{\compacttablewidth}{#1}%
    \fi
    \resizebox{\compacttablewidth}{!}{\usebox{\compacttablebox}}%
    \endgroup
}

\usepackage[pagebackref=true,breaklinks=true,colorlinks,citecolor=citationblue]{hyperref}

\begin{document}

\title{What Makes a Wrong Click? An Empirical Analysis of Decision Reliability and Failure Detection in GUI Agents}

\author{Bin Zeng, Ruoyu Chen, Xianghao Jiao, Wei Wang, Shangquan Sun, Sanyi Zhang, Shiming Liu,
Qunli Zhang, Zhanjie Song, and Xiaochun Cao,~\IEEEmembership{Senior Member,~IEEE}%
\thanks{Bin Zeng and Zhanjie Song are with Tianjin University, Tianjin, China. 
}%
\thanks{Ruoyu Chen is with the University of Chinese Academy of Sciences, Beijing, China.
}%
\thanks{Shangquan Sun is with the College of Computing and Data Science, Nanyang Technological University, Singapore.}
\thanks{Sanyi Zhang is with the School of Data Science and Intelligent Media, Communication University of China, Beijing, China.}
\thanks{Shiming Liu and Qunli Zhang are with the Department of Mechanical Engineering, Imperial College London, UK.}
\thanks{Xianghao Jiao, Wei Wang, and Xiaochun Cao are with Sun Yat-Sen University, China (e-mail: \href{mailto:caoxiaochun@mail.sysu.edu.cn}{caoxiaochun@mail.sysu.edu.cn}).} 
\thanks{Bin Zeng and Ruoyu Chen contributed equally to this work.}%
\thanks{Corresponding author: Xiaochun Cao.}}

\markboth{PREPRINT}{PREPRINT}

\maketitle

\begin{abstract}
Graphical user interface (GUI) agents interpret natural-language instructions and interact with applications through actions such as clicking and typing to complete tasks on users' behalf. However, incorrect clicks may alter application states and affect subsequent observations and decisions, allowing errors to propagate through multi-step interactions. To assess decision reliability before execution, we present an empirical analysis of click-decision failures in reasoning-based GUI agents from three model-internal perspectives: reasoning uncertainty, coordinate uncertainty, and reasoning--action representation coupling. We quantify reasoning uncertainty using chain-of-thought entropy, develop a structure-aware coordinate uncertainty measure that accounts for digit position and coordinate length, and characterize coupling using cosine similarity between reasoning and coordinate-generation hidden representations. Empirically, higher reasoning entropy is associated with erroneous clicks. Accounting for the unequal spatial effects of coordinate digits and uncertainty in coordinate length improves error detection. Our analysis shows that erroneous clicks often exhibit stronger representation-level coupling, indicating that greater reasoning--action similarity does not necessarily imply more reliable decisions. Building on these findings, we combine the three signals through fixed-weight and supervised logistic-regression fusion for click-error detection. Scores are computed from token distributions and hidden representations obtained during standard decoding, without reference annotations for the current decision, additional sampling, or external verifier calls at inference time. Offline experiments on individual click predictions from three GUI agents across four mobile benchmarks demonstrate improved macro-average detection performance over individual signals. Under five-fold episode-grouped cross-validation, supervised fusion achieves a macro-average AUROC of up to 0.7353. Our code will be released at \url{https://github.com/B-Zeng2022/GUI-Failure-Monitoring}.
\end{abstract}


\input{sec/1_intro}

\input{sec/2_related_work}

\input{sec/3_preliminary}

\input{sec/4_analysis_of_click-decision_failures}

\input{sec/5_experiment_of_error_detection}

\input{sec/7_conclusion}

\bibliographystyle{IEEEtran}
\bibliography{main}

\clearpage
\appendices
\input{sec/appendix_related_work}
\input{sec/supp_experimental_setup}
\input{sec/supp_experimental_analyses}
\input{sec/6_limitations}

\end{document}

%% file: sec/1_intro.tex
\section{Introduction}

\IEEEPARstart{R}{ecent} advances in agentic AI have enabled multimodal agents to plan and execute tasks in digital environments on behalf of users~\cite{zhang2026generalizability}. Graphical user interfaces (GUIs) are a primary means through which people access information, communicate, and use digital services. By interpreting natural-language instructions and interacting with these interfaces, GUI agents~\cite{wang2024mobileagent,qin2025uitars,liu2025infiguir1} offer a practical way to assist users across desktop and mobile applications~\cite{nguyen2025guisurvey}. Such capabilities have the potential to reduce repetitive manual operations and simplify the completion of multi-step digital tasks~\cite{liu2026infiguiagent,yang2026macosworld}.

The ability to operate applications on users’ behalf makes decision reliability a central requirement for GUI agents~\cite{chen2026not}.
Once executed, an incorrect click can alter the application state, divert the interaction from the user's goal, and affect subsequent observations and decisions~\cite{shi2025trustworthy}. Its effects may persist or compound over multiple steps, increasing the difficulty of error recovery~\cite{bu2026recovering}.
Consequently, dependable GUI agents should assess the reliability of individual actions before execution~\cite{ning2026misaligned,feng2026cora}.

Although recent studies have begun to investigate reliability and risk control in GUI agents, many approaches rely on reflection, action verification, or corrective replanning, using additional model evaluations to review actions, verify execution outcomes, or revise subsequent decisions~\cite{li2025mobileuse,dai2025vdroid,ning2026misaligned,feng2026cora,han2026vlaa}. These mechanisms primarily review or correct behavior, providing limited insight into the reliability signals produced during the agent's original decision process. Recent hallucination detection methods for multimodal large language models (MLLMs) have shown the value of model-internal signals, such as attention patterns, for identifying unreliable outputs~\cite{jiang2025devils,zhang2025dhcp}. Related GUI-grounding studies have also examined coordinate confidence and uncertainty~\cite{tao2025logitsharpness,wang2026safeground}. Understanding GUI decision reliability beyond spatial grounding also requires examining instruction interpretation, state understanding, planning, and action generation. Within a single decision, an error in instruction interpretation or state understanding may affect subsequent planning and action generation~\cite{shi2025trustworthy,zhu2026agentdebug}. This motivates examining reliability signals both within reasoning and action generation and in the relationship between them.

\begin{figure*}[t] 
  \centering
  \includegraphics[width=0.95\textwidth]{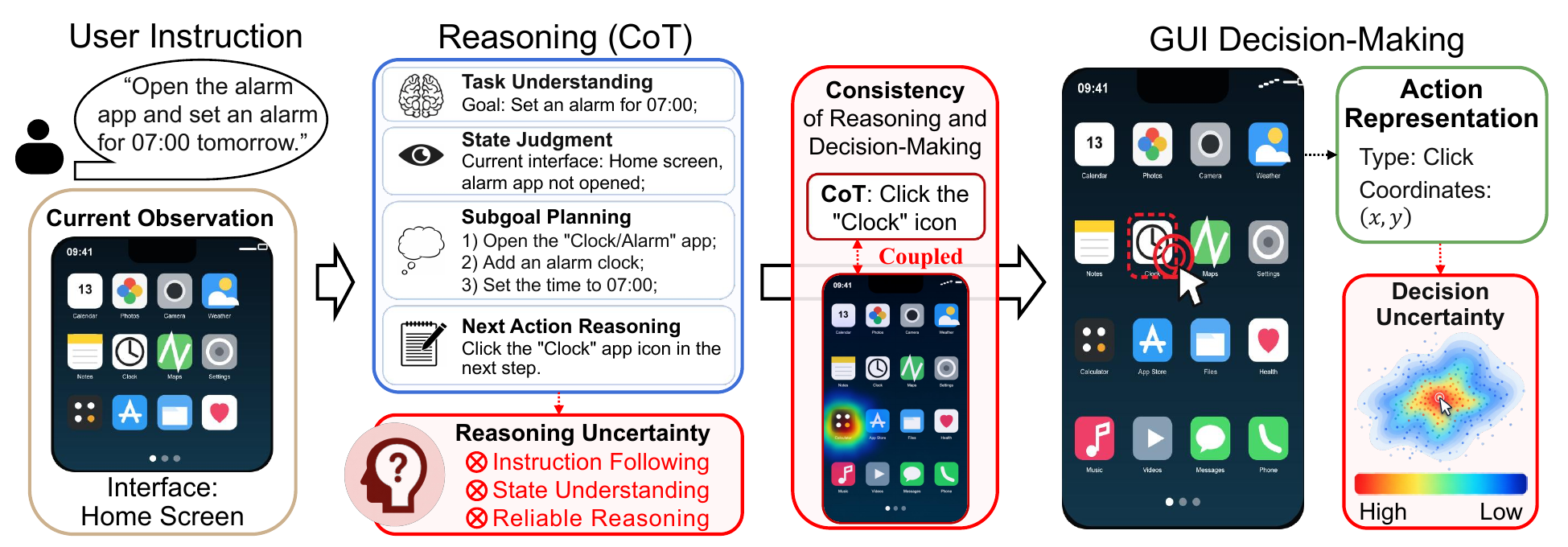}
  \caption{Decision process of a reasoning-based GUI agent and potential reliability issues. Given a user instruction and the current interface, the agent uses intermediate reasoning to interpret the task, assess the interface state, and plan the next operation, then generates a click decision represented by an action type and coordinates. Reasoning uncertainty may reflect difficulties in instruction following, state understanding, or planning, while coordinate uncertainty concerns ambiguity in the predicted click location. Reasoning--action representation coupling characterizes the similarity between hidden representations associated with reasoning and coordinate generation; strong coupling may also occur for incorrect clicks and therefore does not ensure decision correctness.}
  \label{motivation}
\end{figure*}

To investigate these signals, we study click decisions in GUI agents that generate explicit intermediate reasoning, assuming access to their token distributions and hidden representations during standard decoding. Following the reasoning-to-action workflow in Fig.~\ref{motivation}, we consider three complementary perspectives. First, \emph{reasoning uncertainty} characterizes uncertainty in the generated reasoning trace, which we investigate as a potential signal of unreliable decision formation. Second, \emph{coordinate uncertainty} concerns ambiguity in the predicted click location. Its spatial meaning depends on digit position and coordinate length: uncertainty in higher-order digits can involve larger displacements, while alternative coordinate lengths can correspond to substantially different locations. Third, \emph{reasoning--action representation coupling} characterizes the similarity between hidden representations associated with reasoning and coordinate generation. A reasoning trace can be confidently generated yet describe an incorrect plan; close correspondence between reasoning and action representations therefore does not guarantee a correct click.

We first quantify reasoning uncertainty using entropy, coordinate uncertainty using digit-position-aware entropy and coordinate-length uncertainty, and reasoning--action coupling using cosine similarity between their hidden representations.
Our empirical analysis finds that erroneous actions often exhibit stronger representation-level coupling, indicating that greater reasoning--action similarity does not necessarily imply more reliable decisions.
One possible interpretation of strong representation-level coupling is that action generation relies too heavily on the reasoning trace, with insufficient integration of current visual evidence or interaction history.
In this case, an incorrect interpretation or plan may carry over into the final click decision.
Building on these analyses, we combine the signals through fixed-weight and learned fusion to estimate click-error risk after action generation and before execution.
Scoring uses the agent's standard decoding outputs, without reference annotations for the current decision, additional sampling, or external verifier calls.

We evaluate the detector offline on individual click predictions from AgentCPM-GUI-8B~\cite{zhang2025agentcpmgui}, UI-TARS-1.5-7B~\cite{qin2025uitars}, and MAI-UI-8B~\cite{zhou2025maiui} on CMGUI~\cite{xie2026secagent}, CAGUI~\cite{zhang2025agentcpmgui}, AndroidControl with high-level instructions (AC-High)~\cite{li2024androidcontrol}, and GUIOdyssey~\cite{lu2025guiodyssey}.
Under five-fold episode-grouped cross-validation, supervised logistic-regression fusion achieves macro-average AUROC/AP scores of 0.7353\,/\,0.3865, 0.7258\,/\,0.4627, and 0.7164\,/\,0.4165 for the three agents, respectively, with equal weight assigned to each benchmark.
Our main contributions are summarized as follows:

\begin{itemize}

\item We systematically analyze GUI click-decision failures through reasoning uncertainty, coordinate uncertainty, and reasoning--action representation coupling. Erroneous clicks often exhibit stronger coupling, providing diagnostic information beyond the two uncertainty signals.

\item We propose a structure-aware coordinate uncertainty measure that captures the unequal spatial effects of digit positions and uncertainty in coordinate length. Ablations demonstrate the value of both components for identifying incorrect clicks.

\item We fuse the three signals for pre-execution click-error detection without additional sampling or external verifier calls. Experiments across three agents and four mobile benchmarks show improved macro-average performance over individual signals and assess transferability.

\end{itemize}

%% file: sec/2_related_work.tex
\section{Related Work}
\subsection{Mobile GUI Agents}
Mobile GUI agents translate user instructions and interface observations into executable actions through visual perception, reasoning, and device control~\cite{wang2024mobileagent,qin2025uitars}. Early vision-centric systems such as Mobile-Agent~\cite{wang2024mobileagent} combine screenshot understanding, planning, and execution. Recent agents incorporate explicit intermediate reasoning: UI-TARS~\cite{qin2025uitars} integrates perception, reasoning, and action within a native architecture, InfiGUI-R1~\cite{liu2025infiguir1} develops deliberative GUI reasoning, and AgentCPM-GUI~\cite{zhang2025agentcpmgui} and MAI-UI~\cite{zhou2025maiui} incorporate reasoning into mobile action generation. To assess how reasoning affects interaction performance, Zhang \textit{et al.}~\cite{zhang2025cotgui} examine chain-of-thought reasoning across static and interactive settings. Benchmarks evaluate instruction-conditioned Android interaction (AndroidControl~\cite{li2024androidcontrol}), cross-application navigation (GUIOdyssey~\cite{lu2025guiodyssey}), and Chinese mobile interfaces (CMGUI-Bench~\cite{xie2026secagent} and CAGUI~\cite{zhang2025agentcpmgui}). While these studies evaluate agent capabilities, our work focuses on decision reliability. Specifically, we analyze reasoning uncertainty, structure-aware coordinate uncertainty, and reasoning--action representation coupling as signals of click-decision failure and combine these model-internal signals to detect incorrect clicks.

\subsection{Hallucination Detection in LLMs and MLLMs}
MLLMs combine visual and textual inputs for cross-modal understanding and generation~\cite{alayrac2022flamingo,li2023blip2}, but may produce content unsupported by the input image~\cite{li2023evaluating,guan2024hallusionbench,bai2024hallucination}. CHAIR~\cite{rohrbach2018objecthallucination} measures object hallucinations in captions using reference annotations, POPE~\cite{li2023evaluating} tests object existence through binary questions, and M-HalDetect~\cite{gunjal2024detecting} provides approximately 16K fine-grained annotations for detector training and evaluation. Reference-free multimodal approaches use predictive uncertainty and related output signals~\cite{li2024referencefree,zhang2024vluncertainty}. Related LLM methods include SelfCheckGPT~\cite{manakul2023selfcheckgpt}, which assesses consistency across sampled responses, and semantic entropy~\cite{farquhar2024naturedetecting}, which measures uncertainty across semantically grouped generations. Semantic Entropy Probes~\cite{kossen2024semanticprobes} approximate semantic entropy from the hidden states of a single generation, while ICR Probe~\cite{zhang2025icrprobe} characterizes hidden-state evolution across layers. For multimodal verification and diagnosis, UNIHD~\cite{chen2024unified} uses additional models and tools, Jiang \textit{et al.}~\cite{jiang2025devils} identify intermediate-layer attention signals distinguishing faithful from hallucinated object tokens, and DHCP~\cite{zhang2025dhcp} examines cross-modal attention patterns. These studies motivate our use of generation-time internal evidence to assess the reliability of GUI reasoning and structured action generation.

\subsection{GUI Hallucinations and Action Reliability}
GUI hallucination studies address evaluation and mitigation: VGA~\cite{meng2024vga} reduces hallucinations through image-centric fine-tuning for GUI comprehension, GUI-HalluBench~\cite{zhang2026guihallubench} evaluates confusion and fabricated hallucinations in grounding, and HalluClear~\cite{jin2026halluclear} combines a GUI hallucination taxonomy, calibrated model-judge evaluation, and post-training mitigation. Chen \textit{et al.}~\cite{chen2026not} use subset-based attribution~\cite{chen2024less,chen2025lima,chen2025vps,chen2026eagle} constraints to align visual evidence attributed to GUI reasoning--action sequences with target-element priors during training. More broadly, safety and reliability are essential for deploying agent systems in practice, with related work addressing interface security, safety alignment, adversarial robustness, and privacy protection~\cite{chen2019gui,xu2026refining,he2026automatic,ma2025grey,lv2024safe,li2026multi}. Beyond hallucination, V-Droid~\cite{dai2025vdroid} verifies candidate actions, while MobileUse~\cite{li2025mobileuse} uses hierarchical reflection for error detection and recovery. Bu \textit{et al.}~\cite{bu2026recovering} introduce GUI-RobustEval to benchmark recovery from policy-induced errors and RoTS to synthesize recovery trajectories for training. Ning \textit{et al.}~\cite{ning2026misaligned} detect and correct misaligned actions before execution. MobileSafetyBench~\cite{lee2026mobilesafetybench} evaluates harmful behavior. SafeGround~\cite{wang2026safeground} uses sampled spatial dispersion and threshold calibration for selective execution, while CORA~\cite{feng2026cora} applies conformal risk control. Our study assesses click-decision reliability, including failures beyond hallucination, through reasoning uncertainty, structure-aware coordinate uncertainty, and reasoning--action representation coupling. We fuse these signals from token distributions and hidden states obtained during standard decoding to detect incorrect clicks after generation and before execution, without additional sampling or external verifier calls.

%% file: sec/3_preliminary.tex
\section{Preliminaries and Problem Formulation}
This section formalizes mobile GUI interaction, introduces the model-internal evidence available during standard decoding, and defines pre-execution click-failure detection. We first specify the reasoning and action outputs, then describe the observable generation signals, and finally formulate the mapping from these signals to click-error risk.

\subsection{Mobile GUI Interaction}
\label{sec:gui_action_generation}
A mobile GUI agent interacts with an environment by observing the current interface state and generating an executable action at each interaction step. At step $t$, we denote the user instruction by $q$, the current screenshot by $I_t$, and the interaction history preceding the current step by $H_{t-1}$. The history may contain previous observations, generated responses, and executed actions. The multimodal context available to the agent is therefore represented as
\begin{equation}
X_t=(I_t,q,H_{t-1}).
\label{xt}
\end{equation}

Given $X_t$, a GUI agent parameterized by $\theta$ autoregressively generates a response $ G_{\theta}(X_t) = (g_1, g_2, \ldots, g_{L_t}) $,
where $g_i$ is the token generated at position $i$ and $L_t$ denotes the length of the generated response. 
For agents that explicitly produce intermediate reasoning before an executable action, we further decompose the response as
\begin{equation}
Y_t = G_{\theta}(X_t) = (R_t, A_t),
\label{yt}
\end{equation}
where $R_t$ denotes the chain-of-thought (CoT) reasoning process and $A_t$ denotes the structured action output.

In this work, we instantiate action-level reliability assessment on click actions, one of the most fundamental interaction operations in mobile GUI tasks. After parsing the structured action output $A_t$, the predicted click action is represented as
\begin{equation}
\hat{a}_t=(\texttt{click},\hat{p}_t),
\qquad
\hat{p}_t=(\hat{x}_t,\hat{y}_t),
\label{tap_action}
\end{equation}
where $\hat{a}_t$ denotes the predicted action at step $t$, $\texttt{click}$ specifies the action type, and $\hat{p}_t$ denotes the predicted interaction location. Following the output conventions adopted by the evaluated GUI agents, $\hat{x}_t$ and $\hat{y}_t$ are normalized integer coordinates in $[0,999]$. For each coordinate dimension $c\in\{x,y\}$, its decimal representation is $\hat{c}_t=\sum_{j=1}^{L_c}10^{L_c-j}d^{c}_j$, where $1\leq L_c\leq3$ denotes the number of generated digit positions and $d^{c}_j\in\{0,\ldots,9\}$ is the digit generated at position $j$. 
Here, decimal digit positions describe the numerical coordinate representation and are distinct from tokenizer-dependent output-token positions. Different digit positions have unequal spatial effects, while continuation and termination decisions determine coordinate length.

\subsection{Model-Internal Signals}
\label{sec:model_internal_signals}
Our framework assumes access to the output logits and hidden representations of the GUI agent during its standard autoregressive decoding process. No additional sampling pass or modification to the underlying action policy is required. For token-level quantities, we suppress the interaction-step index $t$; the context and response variables $X_t$, $R_t$, and $A_t$ retain it explicitly. Given the context $X_t$, at generation position $i$, the model produces a logit vector 
${l}_i={l}_i(X_t,g_{<i}) \in\mathbb{R}^{|\mathcal{V}|}$, 
where $\mathcal{V}$ denotes the model vocabulary and $g_{<i}$ represents the previously generated tokens. For any $v\in\mathcal{V}$, applying softmax to ${l}_i$ gives the predictive distribution $p_i(v\mid X_t,g_{<i})$ over the vocabulary. 

We quantify token-level predictive uncertainty using the Shannon entropy of the full-vocabulary distribution: 
\begin{equation} 
\mathcal{H}_i=
-\sum_{v\in\mathcal{V}}
p_i(v\mid X_t,g_{<i})\log_2 p_i(v\mid X_t,g_{<i}),
\label{eq:token_entropy}
\end{equation}
where a larger $\mathcal{H}_i$ indicates that the probability mass is dispersed across more candidate tokens, suggesting that the model is relatively uncertain about its next output, whereas a smaller value indicates a more concentrated prediction. 

In addition to output probabilities, we consider the hidden representations associated with the generated response. Let $\mathbf{h}_{i}^{(\ell)} \in\mathbb{R}^{d}$ denote the hidden representation associated with token $g_{i}$ at decoder layer $\ell$, where $d$ is the hidden dimension. We use $\mathcal{I}_R$ and $\mathcal{I}_A$ to denote the token-index sets corresponding to $R_t$ and $A_t$, respectively. For each coordinate dimension $c\in\{x,y\}$, $\mathcal{I}_c\subseteq\mathcal{I}_A$ denotes its output-token positions; these token indices are distinguished from the decimal digit indices introduced above. The coordinate-decision representations $\mathbf{h}_x^{(\ell)}$ and $\mathbf{h}_y^{(\ell)}$ are recorded immediately before the first token of the $x$- and $y$-coordinate sequences, respectively, separately from the token-indexed representations used to summarize reasoning. Token-level entropy provides a basis for examining uncertainty within reasoning and coordinate generation, while hidden representations allow us to investigate the representation-level relationship between reasoning and action.

\subsection{Pre-execution Click-Failure Detection}
\label{sec:click_failure_formulation}

For a predicted click at step $t$, let $y_t\in\{0,1\}$ be its benchmark-defined correctness label ($1$: incorrect; $0$: correct). After generating $Y_t$ and before executing $\hat{a}_t$, the detector uses $Y_t$ and decoding evidence $\mathcal{O}_t$: predictive distributions and token representations $\{(p_i,\mathbf{h}_i^{(\ell^\star)})\}_{i=1}^{L_t}$, together with coordinate-decision representations states $\mathbf{h}_x^{(\ell^\star)}$ and $\mathbf{h}_y^{(\ell^\star)}$, where $\ell^\star$ denotes the final decoder layer. Click-error scoring is defined as
\begin{equation}
\begin{aligned}
s_t
&=D_{\phi}(Y_t,\mathcal{O}_t)\\
&=F_{\phi}\!\left(
H_{\mathrm{CoT},t},
U_{\mathrm{coord},t},
C_{\mathrm{RA},t}
\right),
\end{aligned}
\label{eq:preexecution_click_failure}
\end{equation}
where $D_\phi$ assigns a risk score $s_t\in\mathbb{R}$ intended to rank incorrect clicks above correct ones. The inputs to $F_\phi$ are, respectively, reasoning uncertainty, structure-aware coordinate uncertainty, and reasoning--action representation coupling at the same step $t$. $F_\phi$ is either a fixed weighted rule or a learned aggregator, with $\phi$ denoting its fixed weights or learned parameters. Supervised fitting may use labeled training decisions; scoring the current decision requires no correctness annotation, subsequent observation, execution feedback, additional sampling, or external verifier call.

%% file: sec/4_analysis_of_click-decision_failures.tex
\section{Analysis of Click Decision Failures}
\label{sec:empirical_analysis}


\begin{figure*}[!t]
  \centering
  \includegraphics[width=\textwidth]{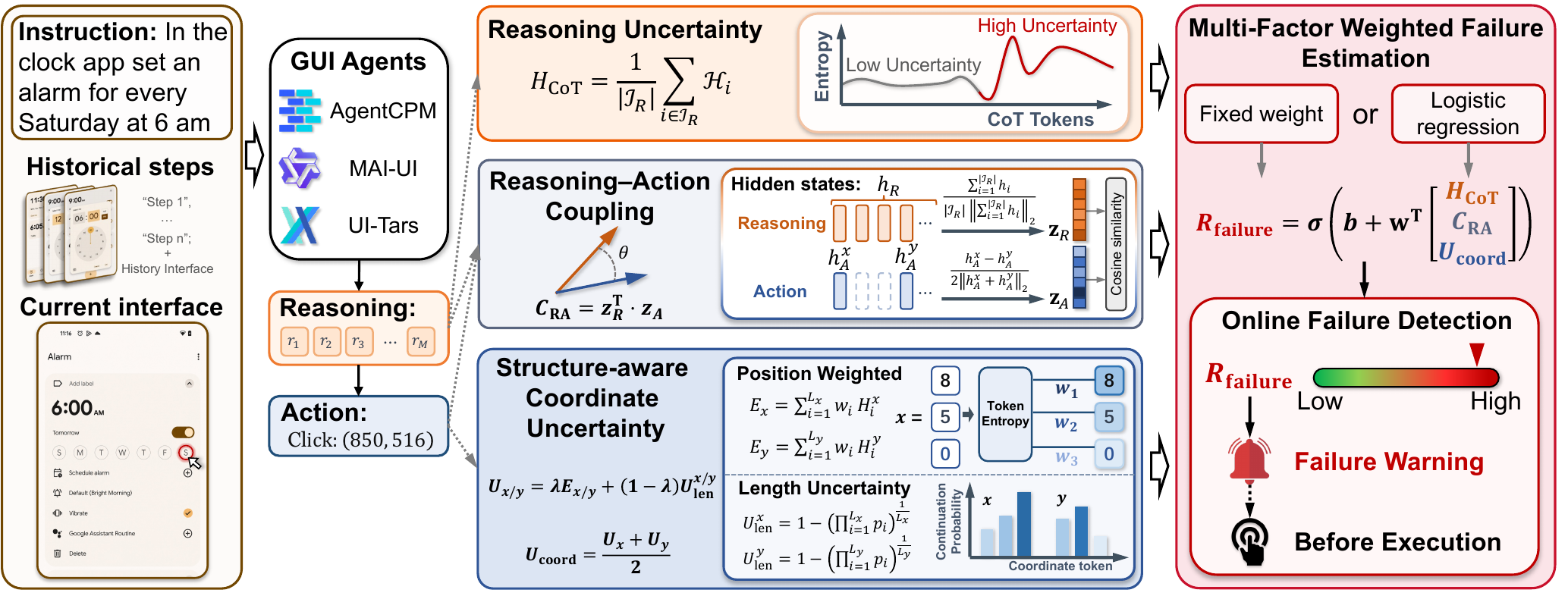}
  \caption{Overview of the proposed click-failure detection framework. The framework extracts reasoning uncertainty, structure-aware coordinate uncertainty, and reasoning--action representation coupling from standard decoding, then combines these signals through fixed-weight or learned fusion to estimate click-error risk before execution.}
  \label{framework}
\end{figure*}

We analyze predictions from AgentCPM-GUI, MAI-UI, and UI-TARS on CMGUI, CAGUI, AndroidControl, and GUIOdyssey, with click correctness defined by each benchmark's protocol. We use AUROC to assess how well each signal ranks incorrect clicks ($y=1$) above correct ones ($y=0$), with macro-averages weighting the four benchmarks equally. Fig.~\ref{framework} summarizes the signal extraction and fusion.

\subsection{Reasoning Uncertainty and Decision Failure}
\label{sec:reasoning_error_analysis}
We first examine whether uncertainty in explicit intermediate reasoning can provide early warning of action errors. Since the reasoning trace reflects instruction following, interpretation of the current interface in light of interaction history, and planning of the next action, its uncertainty may indicate difficulties in these processes.

Over the reasoning-token indices $\mathcal{I}_R$ we compute the reasoning uncertainty as 
\begin{equation}
H_{\mathrm{CoT}} = \frac{1}{|\mathcal{I}_R|}
\sum_{i\in\mathcal{I}_R}\mathcal{H}_i,
\label{reasoning_entropy}
\end{equation}
where $|\mathcal{I}_R|$ is the number of reasoning tokens. Averaging reduces the direct dependence of the score on reasoning length. A higher $H_{\mathrm{CoT}}$ indicates greater uncertainty in token prediction during the reasoning process, which may reflect difficulty in following the instruction, interpreting the current interaction state, or determining an appropriate next-step decision.

Table~\ref{tab:diagnostic_signal_summary} summarizes the three signals considered in this section. Reasoning uncertainty achieves macro-average AUROC values of $0.6413$, $0.6923$, and $0.6217$ for AgentCPM-GUI, MAI-UI, and UI-TARS, respectively. Across all twelve agent–benchmark configurations, its failure-identification ability is consistently effective, indicating that higher reasoning entropy more often ranks erroneous decisions above correct ones. These results support using reasoning uncertainty as a diagnostic signal of unreliable decision formation. Because the score summarizes the reasoning trace, we separately examine uncertainty in the spatial specification of the resulting click.

\begin{table}[!htbp]
\centering
\caption{Macro-average AUROC of the diagnostic signals for three models across four benchmarks}
\label{tab:diagnostic_signal_summary}
\setlength{\tabcolsep}{6pt}
\compacttable{0.95\linewidth}{%
\begin{tabular}{lccc}
\toprule
Model & $H_{\mathrm{CoT}}$ & $U_{\mathrm{coord}}$ & $C_{\mathrm{RA}}$ \\
\midrule
AgentCPM-GUI~\cite{zhang2025agentcpmgui} & 0.6413 & 0.6922 & 0.5937 \\
MAI-UI~\cite{zhou2025maiui} & 0.6923 & 0.5892 & 0.6381 \\
UI-TARS~\cite{qin2025uitars} & 0.6217 & 0.6838 & 0.6389 \\
\bottomrule
\end{tabular}
}
\end{table}



\subsection{Structure-aware Uncertainty in Coordinate Generation}
\label{sec:coordinate_error_analysis}
Next, we examine uncertainty in the spatial specification of the click. Because each coordinate is an ordered digit sequence, interpreting its uncertainty requires accounting for the spatial effects of digit position and the choice of coordinate length.

\subsubsection{Digit Position and Uncertainty}
For coordinate dimension $c\in\{x,y\}$, let $i^{c}_j$ denote the output-token position aligned with digit $d^{c}_j$. We group the corresponding full-vocabulary entropies $\mathcal{H}_{i^{c}_j}$ by decimal position and coordinate length. 

Table~\ref{tab:coordinate_digit_profile} reports the resulting position-wise measurements for AgentCPM-GUI and MAI-UI. Across all settings, entropy increases from higher-order to lower-order positions. For example, the mean entropies of AgentCPM-GUI on CMGUI are $0.3118$, $1.0809$, and $1.9611$ for the hundreds, tens, and ones positions. The same ordering holds for MAI-UI, and the tens position is less uncertain than the ones position for two-digit coordinates in every reported setting. Thus, uncertainty is distributed unevenly across the digits of a coordinate.

\begin{table}[!htbp]
    \centering
    \caption{Mean predictive entropy at coordinate-digit positions}
    \label{tab:coordinate_digit_profile}
    \compacttable{0.95\linewidth}{%
    \renewcommand{\arraystretch}{1.12}
    \begin{tabular}{l l | S S S | S S}
        \toprule
        \multirow{2}{*}{Model}
        & \multirow{2}{*}{Dataset}
        & \multicolumn{3}{c|}{3-Digit}
        & \multicolumn{2}{c}{2-Digit} \\
        \cmidrule(lr){3-5}
        \cmidrule(lr){6-7}
        &
        & \multicolumn{1}{c}{Hundreds}
        & \multicolumn{1}{c}{Tens}
        & \multicolumn{1}{c|}{Ones}
        & \multicolumn{1}{c}{Tens}
        & \multicolumn{1}{c}{Ones} \\
        \midrule

        \multirow{4}{*}{\makecell[l]{Agent\\CPM-GUI}}
        & CMGUI           & 0.3118 & 1.0809 & 1.9611 & 0.5675 & 1.7750 \\
        & AC-High & 0.2787 & 0.7671 & 0.8365 & 0.2169 & 0.3993 \\
        & CAGUI           & 0.2144 & 1.0982 & 2.0589 & 0.5187 & 1.9039 \\
        & Odyssey         & 0.3035 & 1.1240 & 1.6340 & 0.5579 & 1.3709 \\
        \midrule

        \multirow{4}{*}{MAI-UI}
        & CMGUI           & 0.1912 & 0.7454 & 1.8229 & 0.4836 & 2.0558 \\
        & AC-High & 0.3060 & 0.6589 & 1.6257 & 0.3462 & 1.4423 \\
        & CAGUI           & 0.2287 & 0.7765 & 1.7553 & 0.4433 & 1.7121 \\
        & Odyssey         & 0.3420 & 1.2868 & 2.1928 & 0.8122 & 2.3848 \\
        \bottomrule
    \end{tabular}
    }
\end{table}

Geometrically, with the remaining digits fixed, changes in higher-order digits induce substantially larger coordinate displacements than comparable changes in lower-order digits. Such displacements are therefore more likely to move a predicted click outside the intended target region. Semantically, the predicted coordinate encodes the agent's final target selection; uncertainty that shifts the click to a different UI element is therefore more likely to reflect a change in the intended action rather than a minor localization variation. 

These observations motivate weighting coordinate uncertainty by decimal position: uniform weighting may overemphasize high-entropy but semantically minor low-order fluctuations while underrepresenting higher-order uncertainty with potentially greater spatial and semantic consequences.

\subsubsection{Coordinate Length Uncertainty}
Coordinate generation requires deciding both which digits to emit and when to stop. Uncertainty about termination can cause large localization errors (e.g., \texttt{57} versus \texttt{570}) or invalid outputs. We therefore use coordinate-length uncertainty to complement digit-level uncertainty in assessing coordinate reliability.


For coordinate dimension $c\in\{x,y\}$, we compute the length confidence $Q^{c}_{\mathrm{len}}$ as the geometric mean of the probabilities assigned to the $L_{c}-1$ continuation decisions after the first digit and a final termination decision. These probabilities are obtained by summing the predictive probability mass over digit tokens and valid coordinate-ending tokens, respectively. The corresponding coordinate length uncertainty is defined as
\begin{equation}
U^{c}_{\mathrm{len}} = 1-Q^{c}_{\mathrm{len}}=1-\Big(\prod_{j=1}^{L_c-1} p_{j,\mathrm{cont}}^{c}
\cdot
p_{\mathrm{term}}^{c}
\Big)^{1/L_c},
\label{eq:coordinate_length_uncertainty}
\end{equation}
where $p_{j,\mathrm{cont}}^{c}$ is the probability of continuing coordinate generation after digit $j$, and $p_{\mathrm{term}}^{c}$ is the probability of terminating the coordinate after its final digit. A larger $U_{\mathrm{len}}^{c}$ indicates greater uncertainty in the continuation and termination decisions that determine the coordinate length.

\subsubsection{Structure-Aware Coordinate Uncertainty}
To account for the unequal place-value roles of coordinate digits, we assign position-specific weights
\begin{equation}
w_{j}^c
=\frac{10^{\alpha(L_{c}-j)}}
{\sum_{k=1}^{L_{c}}10^{\alpha(L_{c}-k)}},
\qquad \alpha\geq 0,
\label{eq:coordinate_position_weights}
\end{equation}
where $\alpha$ controls the relative emphasis on higher-order digit positions. Increasing $\alpha$ concentrates more weight on higher-order digits, emphasizing uncertainty with larger potential spatial effects, while decreasing $\alpha$ makes the weights more uniform across digit positions. When $\alpha=0$, all digit positions are weighted uniformly; when $\alpha=1$, the weights are proportional to their decimal place values. Using the Shannon entropy from Eq.~\eqref{eq:token_entropy}, we obtain
\begin{equation}
E_{c}
=\sum\limits_{j=1}^{L_{c}}
w_{j}^c{\mathcal{H}}_{i_{j}^c},\qquad c\in\{x,y\},
\label{eq:position_weighted_entropy}
\end{equation}
where $E_c$ is the position-weighted predictive entropy for coordinate dimension $c$. This weighting emphasizes uncertainty that can induce larger coordinate shifts and is therefore more likely to change the selected UI element.

We use a weight $\lambda\in[0,1]$ to balance position-weighted uncertainty and coordinate-length uncertainty for each axis, and then average the two axis-level scores:
\begin{equation}
U_{c}=\lambda E_{c}
+(1-\lambda)U_{\mathrm{len}}^{c},\quad
U_{\mathrm{coord}}=\frac{U_{x}+U_{y}}{2},
\label{eq:structured_coordinate_uncertainty}
\end{equation}
where $U_c$ denotes the uncertainty for coordinate dimension $c$. The resulting average, termed structure-aware coordinate uncertainty $U_{\mathrm{coord}}$, jointly captures position-dependent uncertainty in coordinate digits and uncertainty in the continuation and termination decisions that determine coordinate length. 

Table~\ref{tab:coordinate_component_diagnostic} presents a component analysis of coordinate uncertainty for AgentCPM-GUI on CMGUI. Position weighting increases AUROC from $0.5988$ for mean digit entropy to $0.6955$, with the corresponding AUPRC increasing from $0.2675$ to $0.3612$. Incorporating coordinate-length uncertainty further improves AUROC to $0.6963$ and AUPRC to $0.3702$. These results indicate that position weighting accounts for most of the AUROC gain, while coordinate-length uncertainty provides an additional benefit that is more apparent in AUPRC. The ablation supports the effectiveness of the proposed weighting scheme, and the component results are consistent with its spatial motivation. 

\begin{table}[!htbp]
\centering
\caption{Coordinate uncertainty components on CMGUI}
\label{tab:coordinate_component_diagnostic}
\setlength{\tabcolsep}{6pt}
\compacttable{0.75\columnwidth}{%
\begin{tabular}{lcc}
\toprule
AgentCPM-GUI & {{AUROC $\uparrow$}}  & {{AP $\uparrow$}} \\
\midrule
Max digit entropy            & 0.5132 & 0.1643 \\
Mean digit entropy           & 0.5988 & 0.2675 \\
Position-weighted entropy    & 0.6955 & 0.3612 \\
\rowcolor{oursgray}
\textbf{+ Length uncertainty (Ours)}  & \bfseries 0.6963 & \bfseries 0.3702 \\
\bottomrule
\end{tabular}
}
\end{table}

To further contextualize the effectiveness of structure-aware coordinate uncertainty, we compare our method with Probabilistic Confidence (PC) and SafeGround~\cite{wang2026safeground} on shared GUI grounding models. As shown in Table~\ref{tab:coordinate_uncertainty_comparison}, our method achieves higher AUROC than SafeGround on Holo1.5-7B, UI-TARS-1.5-7B, and GTA1-7B, improving by 1.75, 3.95, and 2.57 percentage points, respectively. Notably, unlike SafeGround, which estimates spatial uncertainty from multiple stochastic grounding samples, our uncertainty score is obtained directly from the model's ordinary autoregressive decoding process without additional sampling. 

\begin{table}[!htbp]
    \centering
    \caption{Comparison of uncertainty estimation methods for GUI grounding with PC and SafeGround}
    \label{tab:coordinate_uncertainty_comparison}
    \setlength{\tabcolsep}{7pt}
    \renewcommand{\arraystretch}{1.12}
    \setlength{\aboverulesep}{0pt}
    \setlength{\belowrulesep}{0pt}
    \compacttable{0.75\columnwidth}{%
    \begin{tabular}{lcc>{\columncolor{oursgray}}c}
        \toprule
        \multirow{2}{*}{Model}
        & \multicolumn{3}{c}{AUROC $\uparrow$} \\
        \cmidrule(lr){2-4}
        & PC
        & SafeGround~\cite{wang2026safeground}
        & \textbf{$\boldsymbol{U}_{\mathrm{coord}}$ (Ours)} \\
        \midrule
        Holo1.5-3B
        & 0.7576
        & \textbf{0.8056}
        & 0.7736 \\
        Holo1.5-7B
        & 0.6983
        & 0.7526
        & \textbf{0.7701} \\
        UI-TARS-1.5-7B
        & 0.7844
        & 0.8021
        & \textbf{0.8416} \\
        GTA1-7B
        & 0.6114
        & 0.6344
        & \textbf{0.6601} \\
        MAI-UI-8B
        & {--}
        & {--}
        & \textbf{0.6617} \\
        \bottomrule
    \end{tabular}
    }
\end{table}

These results support using coordinate uncertainty that accounts for spatial structure to identify click errors. Reasoning and coordinate uncertainty describe the predictive distributions within their respective generation spans; the relationship between the reasoning representation and the action-decision representation remains a separate question.

\subsection{Reasoning-Action Representation Coupling}
\label{sec:representation_error_analysis}

Finally, we examine whether similarity between reasoning and action-decision representations is associated with click correctness. Using the final decoder layer $\ell^{\star}$, we obtain the mean-pooled representation of the reasoning span and an action-decision representation
\begin{equation}
\mathbf{z}_{\mathrm{R}}=\frac{1}{|\mathcal{I}_R|}
\sum_{i\in\mathcal{I}_R}\mathbf{h}_{i}^{(\ell^{\star})}, \quad
\mathbf{z}_{\mathrm{A}}=\frac{1}{2}\big(\mathbf{h}_{x}^{(\ell^{\star})}+\mathbf{h}_{y}^{(\ell^{\star})}\big),
\label{eq:pooled_reasoning_action}
\end{equation}
where $\mathbf{h}_{x}^{(\ell^{\star})}$ and $\mathbf{h}_{y}^{(\ell^{\star})}$ denote the coordinate-decision representations, obtained immediately before generating the first token of the $x$- and $y$-coordinate sequences, respectively. We characterize the representation coupling with cosine similarity:
\begin{equation}
C_{\mathrm{RA}}
=\frac{\langle\mathbf{z}_{\mathrm{R}},\mathbf{z}_{\mathrm{A}}\rangle}
{\|\mathbf{z}_{\mathrm{R}}\|_2\|\mathbf{z}_{\mathrm{A}}\|_2},
\label{eq:reasoning_action_coupling}
\end{equation}
where $C_{\mathrm{RA}}$ measures similarity between the mean-pooled reasoning representation and the averaged coordinate-boundary representation. 
In Table~\ref{tab:diagnostic_signal_summary}, using $C_{\mathrm{RA}}$ directly as a failure score yields macro-average AUROC values of $0.5937$, $0.6381$, and $0.6389$ for AgentCPM-GUI, MAI-UI, and UI-TARS, respectively. Greater representation similarity thus tends to rank erroneous clicks above correct ones, establishing a diagnostic association with click errors.

One possible interpretation is that stronger coupling accompanies action generation that remains anchored to the reasoning trace, so that an incorrect plan could carry over into the click. Representation similarity alone, however, does not establish this mechanism or measure how reasoning, visual observations, and interaction history contribute to the decision.

\subsection{Multi-Factor Weighted Failure Estimation}
Motivated by the diagnostic value of these three signals, we combine their scores to detect GUI-agent click errors across diverse failure types. For fixed-weight fusion, we instantiate $s_t$ in Eq.~\eqref{eq:preexecution_click_failure} as $R_{\mathrm{failure}}$, with $z(\cdot)$ denoting $Z$-score standardization:
\begin{equation}
R_{\mathrm{failure}}=w_H z(H_{\mathrm{CoT}})+w_U z(U_{\mathrm{coord}})+w_C z(C_{\mathrm{RA}}),
\label{eq:three_view_risk}
\end{equation}
where $w_H,w_U,w_C\geq0$ and $w_H+w_U+w_C=1$. All signals are oriented such that larger values indicate greater failure risk. The standardized signals can be combined using fixed weights or logistic regression, which learns their relative contributions from labeled training data.

%% file: sec/5_experiment_of_error_detection.tex
\section{Experiments on Click-Failure Estimation}
\label{sec:evaluation}

\begin{table*}[!tbp]
\centering
\caption{Click-failure detection across GUI agents and benchmarks (AUROC/AP)}
\label{tab:main_error_detection}
\renewcommand{\arraystretch}{1.12}
\compacttable{0.95\linewidth}{%
\begin{tabular}{llccccccc}
    \toprule
    \multirow{1}{*}{Model}
    & \multirow{1}{*}{Dataset}
    & \multicolumn{1}{c}{VAR$_{\mathrm{CoT}}$}
    & \multicolumn{1}{c}{VAR$_{\mathrm{coord}}$}
    & \multicolumn{1}{c}{$H_{\mathrm{CoT}}$}
    & \multicolumn{1}{c}{$U_{\mathrm{coord}}$}
    & \multicolumn{1}{c}{$C_{\mathrm{RA}}$}
    & \multicolumn{1}{c}{$H+U+C$}
    & \multicolumn{1}{c}{Logistic Reg.}
    \\
    \midrule
    \multirow{4}{*}{\makecell[l]{Agent\\CPM-GUI}}
    & CMGUI           
    & 0.5002\,/\,0.1661 & 0.4261\,/\,0.1416 
    & 0.6891\,/\,0.2947
    & 0.6963\,/\,0.3702
    & 0.6076\,/\,0.2225
    & \textbf{0.7579}\,/\,0.4214
    & 0.7571\,/\,\textbf{0.4260} \\
    & AC-High
    & 0.5383\,/\,0.3074 & 0.4453\,/\,0.2496 
    & 0.6503\,/\,0.3757
    & {0.7149}\,/\,0.4423
    & 0.5890\,/\,0.3287
    & 0.7052\,/\,0.4461
    & \textbf{0.7137}\,/\,\textbf{0.4494} \\
    & CAGUI           
    & 0.4607\,/\,0.0776 & 0.3541\,/\,0.0604 
    & 0.6483\,/\,0.1289
    & 0.6395\,/\,0.1661
    & 0.6427\,/\,0.1312
    & 0.7395\,/\,\textbf{0.2173}
    & \textbf{0.7436}\,/\,0.2122 \\
    & Odyssey         
    & 0.5457\,/\,0.2605 & 0.5846\,/\,0.3098 
    & 0.5776\,/\,0.2625
    & 0.7181\,/\,0.4514
    & 0.5356\,/\,0.2479
    & 0.7155\,/\,0.4400
    & \textbf{0.7268}\,/\,\textbf{0.4583} \\
    \midrule

    \multirow{4}{*}{UI-TARS}
    & CMGUI           
    & 0.5925\,/\,0.1305 & 0.6957\,/\,0.1712 
    & 0.6167\,/\,0.1516
    & 0.6869\,/\,0.1546
    & 0.7196\,/\,0.1801
    & 0.7479\,/\,0.1946
    & \textbf{0.7546}\,/\,\textbf{0.2070} \\
    & AC-High
    & 0.5133\,/\,0.3774 & 0.5488\,/\,0.4001 
    & 0.6404\,/\,0.4862
    & 0.6852\,/\,0.5268
    & 0.5869\,/\,0.4067
    & 0.6981\,/\,0.5487
    & \textbf{0.7028}\,/\,\textbf{0.5545} \\
    & CAGUI           
    & 0.4728\,/\,0.3467 & 0.6345\,/\,0.4470 
    & 0.5955\,/\,0.4377
    & 0.6546\,/\,0.5008
    & 0.6783\,/\,0.4940
    & 0.7035\,/\,\textbf{0.5406}
    & \textbf{0.7122}\,/\,0.5402 \\
    & Odyssey         
    & 0.4889\,/\,0.3396 & 0.5844\,/\,0.3837 
    & 0.6342\,/\,0.4364
    & 0.7083\,/\,0.5246
    & 0.5707\,/\,0.3462
    & 0.7279\,/\,0.5361
    & \textbf{0.7337}\,/\,\textbf{0.5490} \\
    \midrule
    
    \multirow{4}{*}{MAI-UI}
    & CMGUI           
    & 0.5278\,/\,0.1439 & 0.6569\,/\,0.1319 
    & 0.6821\,/\,0.1436
    & 0.6250\,/\,{0.1802}
    & 0.6824\,/\,0.1486
    & \textbf{0.7160}\,/\,0.1593
    & 0.7047\,/\,\textbf{0.1655} \\
    & AC-High
    & 0.6064\,/\,0.5199 & 0.6120\,/\,0.4722 
    & 0.7050\,/\,0.5058
    & 0.5623\,/\,0.3780
    & 0.5543\,/\,0.4159
    & 0.7114\,/\,\textbf{0.5227}
    & \textbf{0.7134}\,/\,0.5217 \\
    & CAGUI           
    & 0.4890\,/\,0.3779 & 0.6063\,/\,0.4556 
    & 0.6854\,/\,0.4571
    & 0.5606\,/\,0.4022
    & 0.7097\,/\,0.4938
    & 0.7204\,/\,0.4873
    & \textbf{0.7293}\,/\,\textbf{0.4941} \\
    & Odyssey         
    & 0.4570\,/\,0.2876 & 0.5231\,/\,0.3153 
    & 0.6969\,/\,0.4406
    & 0.6088\,/\,0.3851
    & 0.6062\,/\,0.3932
    & 0.7180\,/\,0.4740
    & \textbf{0.7185}\,/\,\textbf{0.4848} \\
    \bottomrule
\end{tabular}
}
\end{table*}

\subsection{Experimental Setup} 
\label{sec:experimental_setup}
\subsubsection{Models and Benchmarks}
We evaluate AgentCPM-GUI-8B~\cite{zhang2025agentcpmgui}, MAI-UI-8B~\cite{zhou2025maiui}, and UI-TARS-1.5-7B~\cite{qin2025uitars} on four mobile GUI benchmarks: CMGUI~\cite{xie2026secagent}, CAGUI~\cite{zhang2025agentcpmgui}, AndroidControl with high-level instructions (AC-High)~\cite{li2024androidcontrol}, and GUIOdyssey~\cite{lu2025guiodyssey}. Together, these benchmarks cover varied interface languages, application domains, and interaction contexts. Model backgrounds, benchmark descriptions, and detailed implementation settings are provided in Appendix~\ref{sec:supp_experimental_setup}.

\subsubsection{Evaluation Protocol}
We evaluate pre-execution detection offline at the individual-click level. At each step, the agent generates a reasoning trace and structured action from the instruction, current screenshot, and available interaction history. Scores use token distributions and hidden representations from standard decoding, without subsequent observations or execution feedback. We compare individual signals, fixed-weight fusion, logistic regression using only standardized $H_{\mathrm{CoT}}$, $U_{\mathrm{coord}}$, and $C_{\mathrm{RA}}$, and two baselines adapted from Visual Attention Ratio (VAR)~\cite{jiang2025devils}. The baselines measure attention to visual tokens during reasoning (VAR$_{\mathrm{CoT}}$) and coordinate generation (VAR$_{\mathrm{coord}}$), respectively. Fixed weights are agent-specific and remain unchanged across benchmarks. For in-domain logistic regression, we use five-fold episode-grouped cross-validation: all steps from an episode remain in the same fold, and standardization and fitting use only training folds. Held-out predictions are pooled to compute the reported metrics. In overall comparisons, each signal uses predictions for which it is valid, while fused scores require all constituent signals to be valid. The three-factor ablation uses the same subset with all three signals valid for every variant, so its single-signal results can differ from the overall comparisons.

\subsubsection{Evaluation Metrics}
Click correctness follows each benchmark's protocol, with erroneous clicks as the positive class and larger scores indicating greater error risk. We report area under the receiver operating characteristic curve (AUROC) and average precision (AP), with macro-averages weighting the four benchmarks equally.

\subsection{Overall Failure-Estimation Performance}
\label{sec:main_detection_results}

Table~\ref{tab:main_error_detection} compares the three diagnostic signals, their fixed-weight fusion, and the learned fusion with the two VAR baselines across three agents and four benchmarks. The fused scores generally outperform the attention-based baselines, suggesting that predictive uncertainty and representation similarity provide useful reliability cues beyond visual-attention allocation. Individual signals exhibit agent-dependent profiles: coordinate uncertainty is particularly informative for AgentCPM-GUI and UI-TARS, whereas reasoning uncertainty is stronger for MAI-UI. This variation motivates adapting the relative signal contributions to the agent. Compared with fixed-weight fusion, learned fusion improves macro-average AP for all three agents and AUROC for AgentCPM-GUI and UI-TARS, while MAI-UI's AUROC remains unchanged at the reported precision. The AP gains indicate improved precision--recall performance under class imbalance. Both fusion variants use the same signals, so these differences concern their aggregation. The following ablation assesses complementary contributions on a common prediction subset.

\subsection{Ablation and Sensitivity Analyses}
\label{sec:ablation}

We examine how signal combinations, coordinate-score components, and interaction history affect failure detection.

\subsubsection{Contribution of the Three Factors} 
We compare individual signals, pairwise combinations, and the complete fixed-weight score on the same predictions with all three signals valid. For each two-factor score, we retain the corresponding coefficients from the complete $H\!+\!U\!+\!C$ score and renormalize them to sum to one. No weights are selected separately for individual benchmarks. Table~\ref{tab:view_ablation} reports equal-weight macro-average AUROC and AP over the four benchmarks. Every pairwise combination outperforms its constituent signals, and full fusion achieves the highest macro-average AUROC and AP for all three agents. Adding coupling to $H+U$ improves both metrics despite its modest standalone performance. These gains indicate that the three signals provide complementary information for assessing click reliability.

\begin{table*}[!tbp] 
\centering 
\caption{Ablation of the three failure-detection factors (macro-average AUROC/AP)}
\label{tab:view_ablation} 
\setlength{\tabcolsep}{4pt} 
\renewcommand{\arraystretch}{1.10} 
\compacttable{0.95\linewidth}{%
\begin{tabular}{lccccccc} 
\toprule 
Model 
& $H_{\mathrm{CoT}}$ & $U_{\mathrm{coord}}$ & $C_{\mathrm{RA}}$ & $H+U$ & $H+C$ & $U+C$ & $H+U+C$ \\ 
\midrule 
AgentCPM-GUI 
& 0.6413\,/\,0.2654
& 0.6922\,/\,0.3576
& 0.5937\,/\,0.2326
& 0.7149\,/\,0.3720
& 0.6506\,/\,0.2772
& 0.7042\,/\,0.3622
& \textbf{0.7295\,/\,0.3812} \\ 
MAI-UI 
& 0.6923\,/\,0.3868
& 0.5947\,/\,0.3417
& 0.6381\,/\,0.3629
& 0.7035\,/\,0.3997
& 0.7112\,/\,0.4033
& 0.6491\,/\,0.3796
& \textbf{0.7164\,/\,0.4108} \\ 
UI-TARS 
& 0.6225\,/\,0.3778
& 0.6837\,/\,0.4262
& 0.6389\,/\,0.3567
& 0.6999\,/\,0.4446
& 0.6794\,/\,0.4029
& 0.7054\,/\,0.4349
& \textbf{0.7194\,/\,0.4550} \\ 
\bottomrule 
\end{tabular} 
}
\end{table*}

\subsubsection{Structure-Aware Coordinate Uncertainty}
We evaluate digit-position weighting and coordinate-length uncertainty across all three agents and four benchmarks. We compare maximum and mean digit entropy with position-weighted entropy and the complete score that additionally incorporates coordinate-length uncertainty. Table~\ref{tab:coordinate_ablation} compares all variants on the same coordinate-valid subset. Position weighting improves both metrics over maximum and mean entropy for every agent. For AgentCPM-GUI, AUROC increases from $0.6087$ with mean entropy to $0.6897$ with position weighting. Coordinate-length uncertainty adds smaller, consistent gains.

\begin{table}[!htbp]
\centering
\caption{Ablation of coordinate uncertainty (macro-average AUROC/AP)}
\label{tab:coordinate_ablation}
\setlength{\tabcolsep}{4.5pt}
\renewcommand{\arraystretch}{1.10}
\compacttable{0.95\linewidth}{%
\begin{tabular}{lccc}
\toprule
Variant
& AgentCPM-GUI
& MAI-UI
& UI-TARS
\\
\midrule
Max
& 0.5506\,/\,0.2203
& 0.5388\,/\,0.2910
& 0.6212\,/\,0.3462
\\
Mean
& 0.6087\,/\,0.2843
& 0.5582\,/\,0.3149
& 0.6594\,/\,0.4010
\\
Position
& 0.6897\,/\,0.3525
& 0.5889\,/\,0.3353
& 0.6837\,/\,0.4256
\\
\textbf{+ Length}
& \textbf{0.6923\,/\,0.3577}
& \textbf{0.5892\,/\,0.3364}
& \textbf{0.6838\,/\,0.4267}
\\
\bottomrule
\end{tabular}
}
\end{table}

\subsubsection{Interaction History and Reasoning-Action Coupling}
\label{sec:history_coupling_ablation} 
We examine whether interaction history changes how well reasoning--action coupling separates correct and erroneous clicks.
We compare the default setting with its no-history counterpart. $K=0$ retains only the current instruction and screenshot while removing all preceding interaction context. The default $K=3$ additionally retains
available historical text and at most two preceding screenshots. The histories are constructed from preceding reference steps in the evaluation trajectory. For each agent, benchmark, and history configuration, we evaluate the predicted clicks with valid $C_{\mathrm{RA}}$ and use that run's own correctness labels. In addition to AUROC, we measure the standardized coupling gap between erroneous and correct clicks:
\begin{equation}
\Delta_C^{(K)} \!=\!
\mathbb{E}\!\left[z(C_{\mathrm{RA}}^{(K)})\!\mid\! y^{(K)} \!=\!1\right]
\!-\!\mathbb{E}\!\left[z(C_{\mathrm{RA}}^{(K)})\!\mid\! y^{(K)}\!=\!0\right]\!,
\label{eq:coupling_gap}
\end{equation}
where, a positive $\Delta_C^{(K)}$ indicates greater mean representation similarity for erroneous clicks. AUROC evaluates error ranking, while $\Delta_C^{(K)}$ summarizes the direction and magnitude of the standardized difference. 
Table~\ref{tab:history_coupling} shows that retaining history improves coupling AUROC and the standardized coupling gap for all three agents. The AUROC gain is largest for MAI-UI ($+0.1047$), followed by UI-TARS ($+0.0409$) and AgentCPM-GUI ($+0.0083$). AgentCPM-GUI retains similar discrimination without history, whereas MAI-UI is more sensitive to its removal. History may clarify task progress and interface state, making representation similarity more diagnostic of grounding failures.

\begin{table}[!htbp]
\centering
\setlength{\tabcolsep}{7pt}
\renewcommand{\arraystretch}{1.08}
\caption{Effect of interaction history on reasoning--action coupling (macro-averaged over four benchmarks)}
\label{tab:history_coupling}
\compacttable{0.95\linewidth}{%
\begin{tabular}{lccc}
\toprule
Model & $K=0$ & $K=3$ (default) & Change \\
\midrule
\multicolumn{4}{l}{\textit{(a) AUROC of $C$}} \\
AgentCPM-GUI & 0.5854 & 0.5937 & +0.0083 \\
MAI-UI & 0.5335 & 0.6381 & +0.1047 \\
UI-TARS & 0.5979 & 0.6389 & +0.0409 \\
\midrule
\multicolumn{4}{l}{\textit{(b) Coupling gap $\Delta_C^{(K)}$}} \\
AgentCPM-GUI & 0.3134 & 0.3273 & +0.0139 \\
MAI-UI & 0.1597 & 0.4920 & +0.3322 \\
UI-TARS & 0.3426 & 0.4822 & +0.1396 \\
\bottomrule
\end{tabular}
}
\end{table}

\subsection{Cross-Domain Transfer and Robustness}
\label{sec:transfer_robustness}
After examining component contributions, we test whether the learned three-signal detector retains its ranking ability under distribution shifts. Cross-benchmark transfer changes the evaluation domain while holding the agent fixed; cross-agent transfer changes the agent within the same benchmark.

\subsubsection{Cross-Benchmark Transfer}
\label{sec:cross_benchmark_transfer}
\begin{figure*}[!tbp]
\centering
\includegraphics[width=\textwidth]{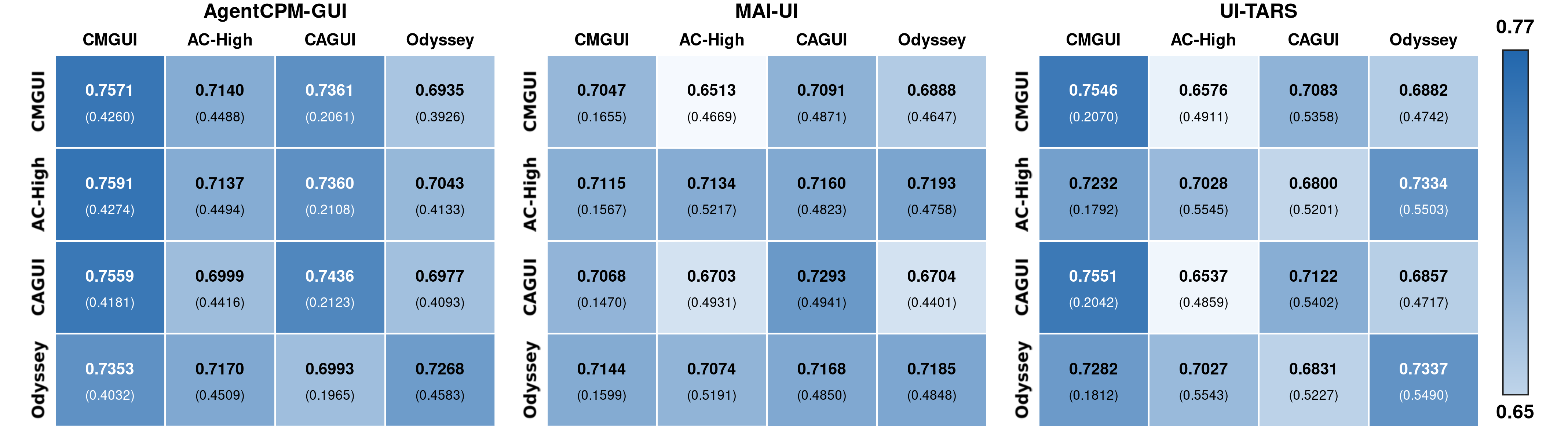}
\caption{Cross-benchmark transfer of the three-signal detector (AUROC, with AP in parentheses).}
\label{fig:cross_benchmark_transfer}
\end{figure*}

We evaluate whether the three-factor logistic-regression detector generalizes across GUI benchmarks. Specifically, the detector is trained on one source benchmark and directly evaluated on the other benchmarks without target-domain labels or parameter adaptation. We consider CMGUI, AC-High, CAGUI, and GUIOdyssey, forming a
$4\times4$ source-target transfer matrix for each agent. Figure~\ref{fig:cross_benchmark_transfer} reports cross-benchmark transfer results, with rows and columns denoting source and target benchmarks, respectively. Transfer retains much of the detector's in-domain ranking ability, suggesting that some diagnostic relationships learned from the three signals are shared across benchmarks. Performance nevertheless varies with the source--target pair: AC-High has the highest mean transfer AUROC, while GUIOdyssey exhibits the largest average gap relative to target-domain training. Several transfer directions match or slightly exceed the corresponding target-domain AUROC. These differences highlight the influence of the source distribution, even when the agent and signal definitions remain unchanged.

\begin{table*}[!b]
\centering
\caption{Error enrichment among highest-risk clicks under different inspection budgets}
\label{tab:selective_filtering}
\setlength{\tabcolsep}{6pt}
\renewcommand{\arraystretch}{1.08}
\compacttable{0.95\linewidth}{%
\begin{tabular}{lcccccccccc}
\toprule
\multirow{2}{*}{Agent}
& \multirow{2}{*}{Overall (\%)}
& \multicolumn{3}{c}{Precision@$b$\% (\%) $\uparrow$}
& \multicolumn{3}{c}{Lift@$b$\% ($\times$) $\uparrow$}
& \multicolumn{3}{c}{Recall@$b$\% (\%) $\uparrow$} \\
\cmidrule(lr){3-5}\cmidrule(lr){6-8}\cmidrule(lr){9-11}
& & 5\% & 10\% & 20\% & 5\% & 10\% & 20\% & 5\% & 10\% & 20\% \\
\midrule
AgentCPM-GUI
& 18.21 & 50.67 & 46.53 & 38.79
& 2.92 & 2.68 & 2.20
& 14.55 & 26.78 & 43.95 \\
MAI-UI
& 25.82 & 45.35 & 47.06 & 45.64
& 1.69 & 1.83 & 1.83
& 8.43 & 18.28 & 36.50 \\
UI-TARS
& 26.81 & 59.39 & 54.08 & 47.77
& 2.31 & 2.08 & 1.83
& 11.53 & 20.76 & 36.59 \\
\bottomrule
\end{tabular}
}
\end{table*}

\subsubsection{Cross-Agent Transfer}
\label{sec:cross_agent_transfer}
\begin{figure}[!htbp]
\centering
\includegraphics[width=0.7\columnwidth]{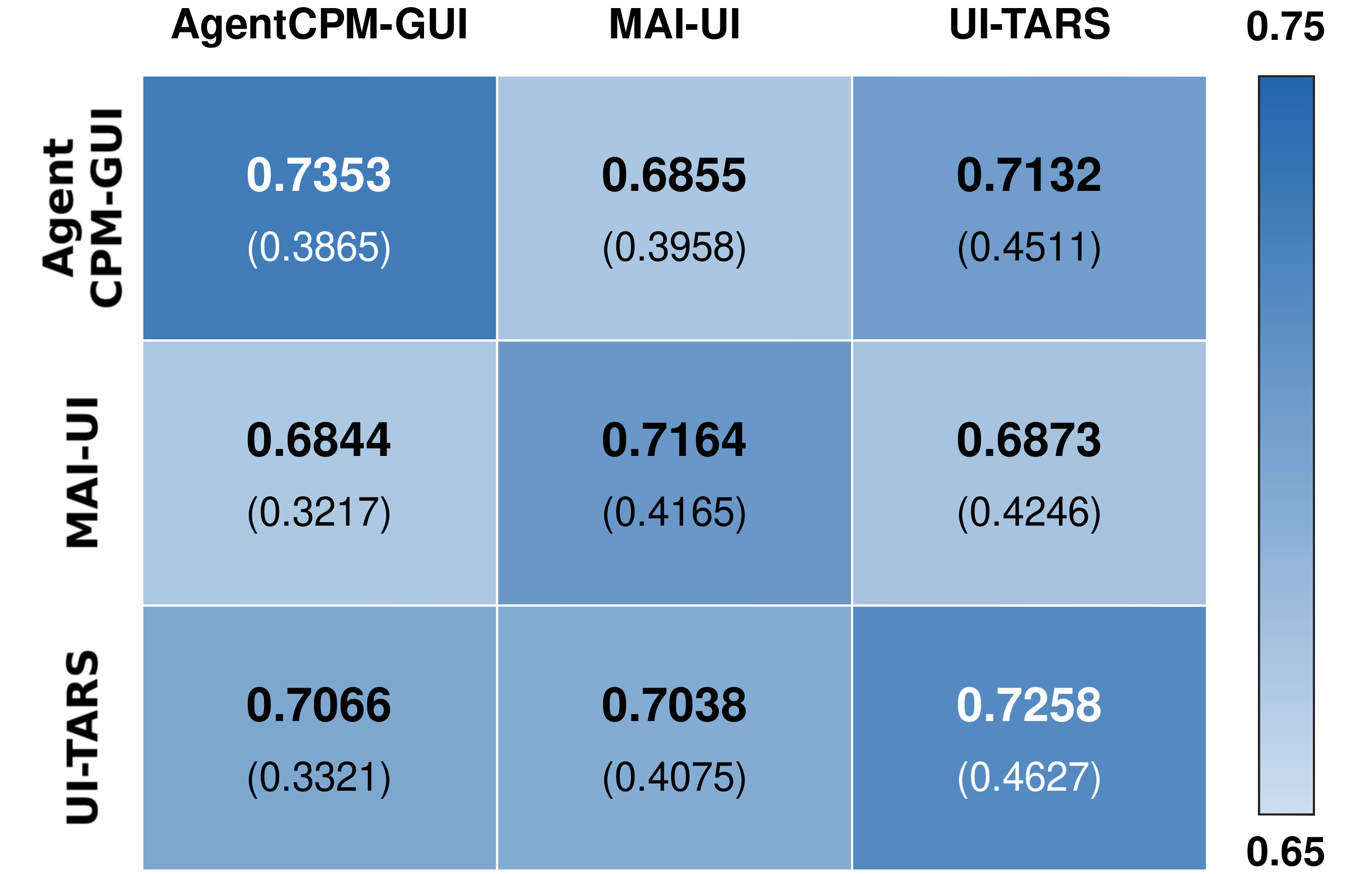}
\caption{Cross-agent transfer performance (macro-average AUROC, with AP in parentheses).}
\label{fig:cross_agent_transfer}
\end{figure}

We train the three-factor logistic-regression detector on one GUI agent and directly evaluate it on another under the same benchmark without parameter adaptation. Each source-target result is computed separately on the four benchmarks and then equally macro-averaged. Figure~\ref{fig:cross_agent_transfer} reports macro-average cross-agent transfer performance. The detector retains useful error ranking, although the average reduction is larger than in cross-benchmark transfer. UI-TARS has the highest mean transfer AUROC as a source agent, while MAI-UI has the lowest. Transfer between AgentCPM-GUI and UI-TARS performs comparatively well, consistent with coordinate uncertainty being informative for both, whereas reasoning uncertainty is more diagnostic for MAI-UI. These differences may require agent-specific signal weighting, helping explain why a combination fitted on one agent can be less effective on another.

\begin{figure*}[!p]
    \centering
    \includegraphics[width=\textwidth]
    {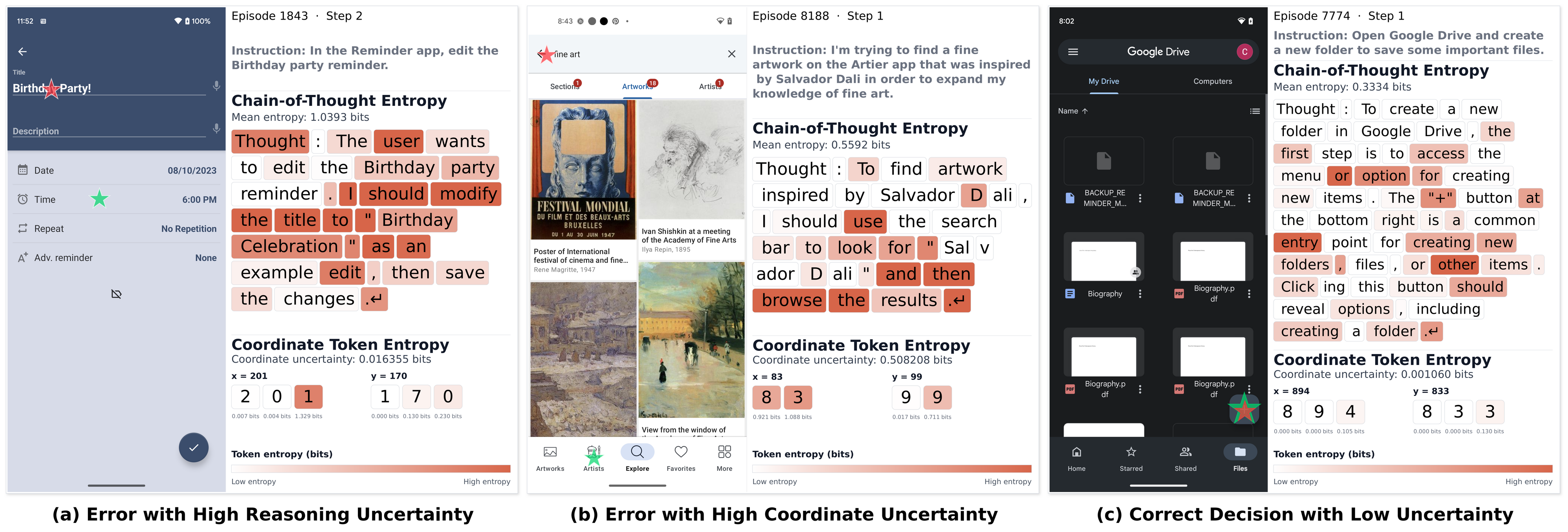}
    \caption{Examples of (a) high reasoning uncertainty and (b) high coordinate uncertainty in erroneous clicks, and (c) low uncertainty in a correct click.}
    \label{fig:case_analysis1}
\end{figure*}

\begin{figure*}[!p]
    \centering
    \includegraphics[width=0.83\textwidth]
    {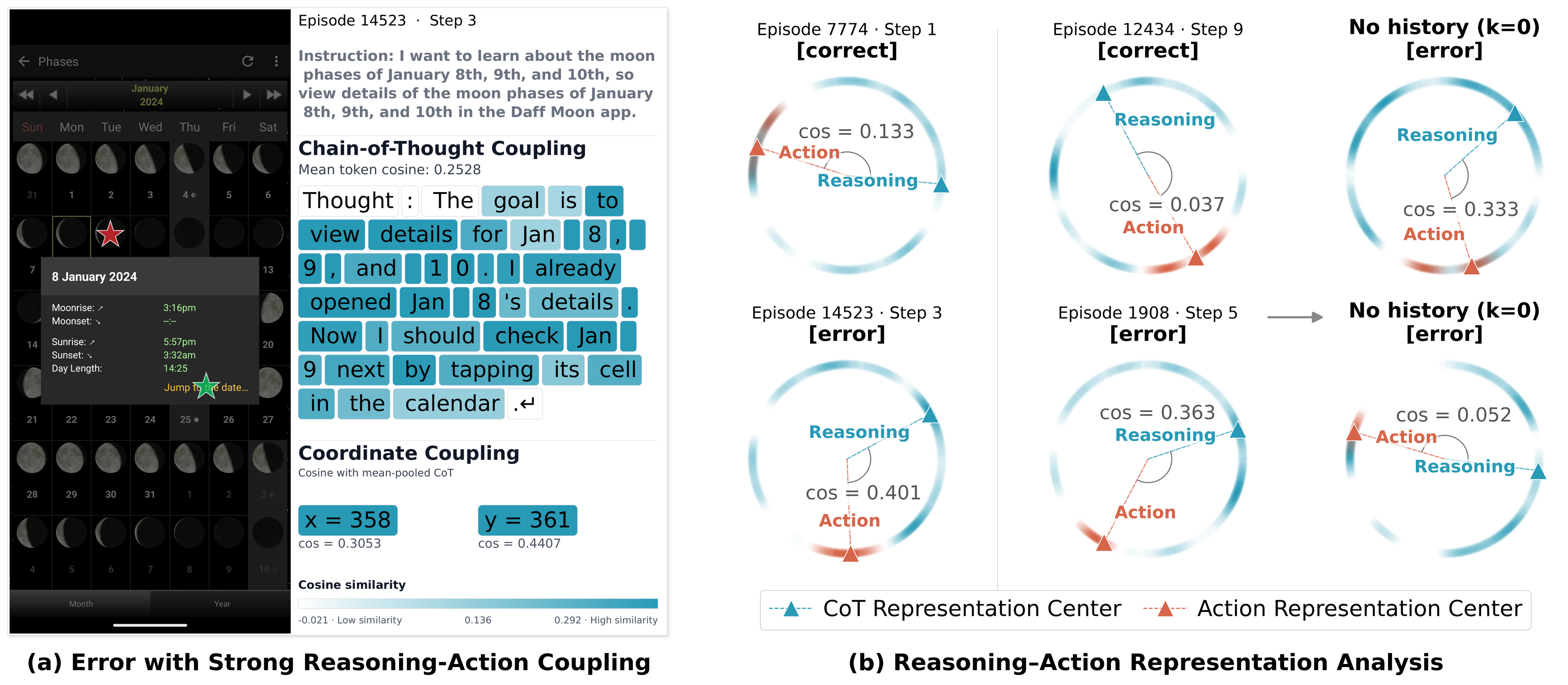}
    \caption{Reasoning--action coupling: (a) an erroneous click with strong coupling and (b) PCA projections of reasoning and action representations.}
    \label{fig:case_analysis2}
\end{figure*}

\begin{figure*}[!p]
    \centering
    \includegraphics[width=\textwidth]
    {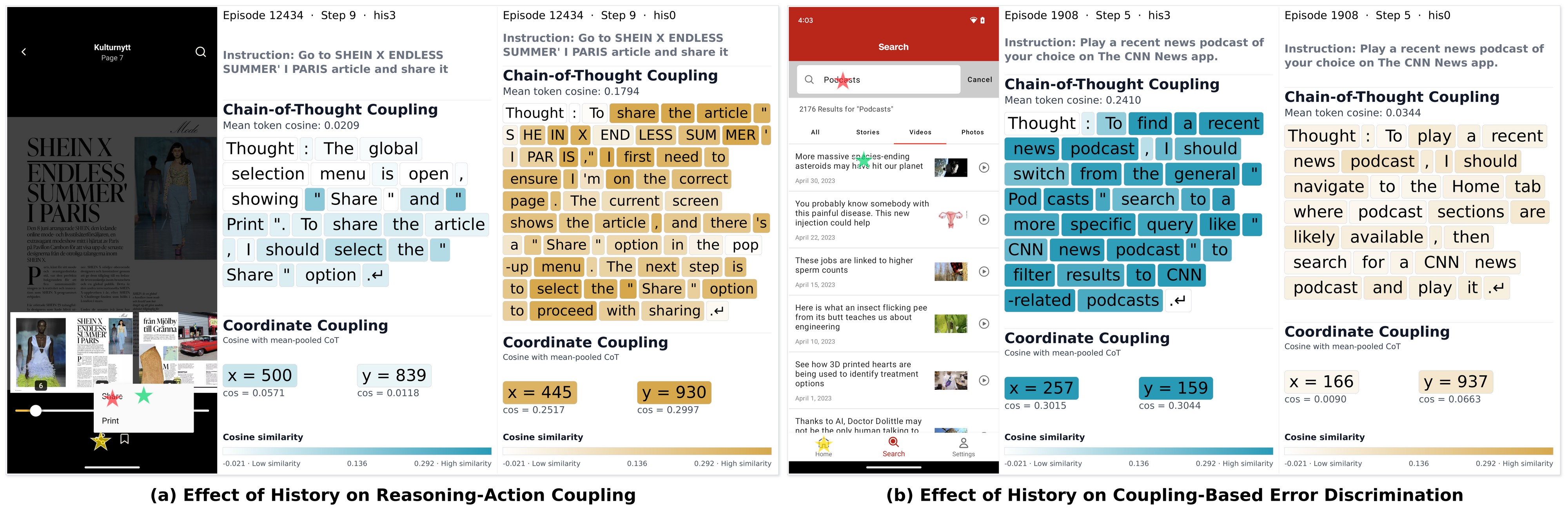}
    \caption{Effects of interaction history on coupling: (a) removing history changes a correct click to an error; (b) both clicks are erroneous, with stronger coupling when history is retained.}
    \label{fig:case_analysis3}
\end{figure*}

\subsection{Practical Utility and Case Analysis}
\label{sec:practical_utility}
We use offline risk-based filtering and qualitative examples to assess the detector's practical utility for reviewing clicks before execution.

\subsubsection{High-Risk Click Identification}
\label{sec:selective_execution}
For an inspection budget $b$, we select the top $b\%$ saved click predictions ranked by the fixed-weight fusion of the three standardized signals, using the agent-specific weights provided in Table~\ref{tab:fixed_aggregation_weights} in Appendix~\ref{sec:supp_experimental_setup}. We report Precision@$b$\%, the proportion of erroneous actions among the selected predictions; Recall@$b$\%, the fraction of all errors captured by the selected set; and Lift@$b$\%, the ratio between Precision@$b$\% and the overall error rate. Larger lift indicates stronger error concentration in the high-risk subset. This offline analysis measures screening utility without executing interventions or measuring downstream task success. Table~\ref{tab:selective_filtering} reports the budget-specific results.

We evaluate filtering budgets of $5\%$, $10\%$, and $20\%$. All metrics are first computed separately for each benchmark and then equally macro-averaged over the four benchmarks.
Table~\ref{tab:selective_filtering} shows error enrichment at every tested budget. At a $5\%$ budget, precision is $50.67\%$, $45.35\%$, and $59.39\%$ for AgentCPM-GUI, MAI-UI, and UI-TARS, respectively, with lifts of $2.92\times$, $1.69\times$, and $2.31\times$. At $20\%$, recall reaches $43.95\%$, $36.50\%$, and $36.59\%$. Precision decreases with budget for AgentCPM-GUI and UI-TARS, whereas MAI-UI peaks at $47.06\%$ at $10\%$. AgentCPM-GUI achieves the strongest relative enrichment, while UI-TARS has the highest precision.

\subsubsection{Case Analysis of Uncertainty Signals}
\label{sec:case_analysis}

Figure~\ref{fig:case_analysis1} illustrates how reasoning and coordinate uncertainty provide complementary cues about click reliability. The green star marks the ground-truth target, the red star denotes the model prediction, and darker orange-red colors indicate higher token-level entropy. In panel~(a), high entropy is widespread throughout the reasoning trace, whereas coordinate uncertainty remains low despite the incorrect click. This case shows that confident coordinate generation can follow uncertain reasoning and still produce an erroneous action. Panel~(b) exhibits pronounced coordinate uncertainty, providing an additional diagnostic cue at the action-generation stage. In panel~(c), high-entropy reasoning tokens are localized rather than pervasive, and coordinate uncertainty is low. The correct click in this case illustrates that occasional token-level uncertainty need not indicate an erroneous action. Together, these cases demonstrate the complementary diagnostic roles of reasoning and coordinate uncertainty.

\subsubsection{Case Analysis of Reasoning--Action Coupling}
\label{sec:case_coupling}

Figure~\ref{fig:case_analysis2} illustrates the relationship between reasoning--action coupling and grounding outcomes, with darker colors indicating stronger representation similarity. In panel~(a), many CoT-token representations exhibit high similarity to the action-decision representation. The CoT proposes selecting the next calendar date despite an open date-details dialog, illustrating how a coherent plan can overlook constraints imposed by the current interface. The first column of panel~(b) similarly shows higher similarity for the erroneous example than for the correct one.
One possible explanation is that coordinate generation remains closely anchored to the CoT plan without sufficiently reconciling it with current visual evidence. Successful grounding may require further processing of clickable regions, occlusion, and interface state, so lower similarity could reflect this additional processing while preserving the intended goal. This interpretation remains a hypothesis: representation similarity does not directly measure reliance on visual evidence. The quantitative coupling score is computed using cosine similarity between the original pooled reasoning and action representations; the PCA projections serve only as illustrations.

\subsubsection{Case Analysis of Interaction History}
\label{sec:case_history}

Figure~\ref{fig:case_analysis3} examines how interaction history affects reasoning--action coupling and its diagnostic value. The green, red, and yellow stars mark the ground-truth target, the default prediction, and the prediction without history, respectively. In panel~(a), retaining history yields a correct click with lower coupling, whereas removing history produces an erroneous click with stronger coupling. In panel~(b), both settings produce erroneous clicks, but coupling is stronger with history. These opposite shifts illustrate how history can sharpen the contrast between correct and erroneous predictions without uniformly lowering coupling.
A possible interpretation is that history provides a clearer account of task progress and interface state, helping the agent ground its plan in the current interface. An erroneous decision can nevertheless remain closely aligned with an unsuitable CoT plan even when history is available, as panel~(b) illustrates. In this case, history makes the error more distinguishable through coupling without correcting the action itself. These observations suggest that coupling's diagnostic value depends on the available context. The low-coupling error without history also shows that representation similarity alone cannot capture every failure pattern, supporting its joint use with generation uncertainty.

%% file: sec/7_conclusion.tex
\section{Conclusion}
\label{sec:conclusion}

We examined click-decision failures in GUI agents through reasoning uncertainty, structure-aware coordinate uncertainty, and reasoning--action representation coupling. Accounting for digit position and coordinate length improves uncertainty-based error ranking, while greater reasoning--action similarity can accompany incorrect clicks. Combining these signals improves detection and retains useful ranking ability across benchmarks and agents. Offline risk-filtering results further support prioritizing high-risk clicks for review before execution. These findings highlight the value of jointly examining uncertainty within generation and representation relationships across stages when assessing GUI-agent decision reliability.

%% file: sec/appendix_related_work.tex
\section{Additional Related Work}
\label{sec:additional_related_work}
\subsection{GUI Grounding and Uncertainty Estimation}
GUI grounding maps instructions or action descriptions to interface elements, regions, or coordinates~\cite{cheng2024seeclick,gou2025uground}. SeeClick~\cite{cheng2024seeclick} introduces grounding pre-training and ScreenSpot, while UGround~\cite{gou2025uground} scales supervision across mobile, web, and desktop interfaces. GUI-Actor~\cite{wu2025guiactor} uses an attention-based action head to localize regions without generating textual coordinates. At test time, Focus~\cite{tang2025focus} combines fast grounding with deliberate visual reasoning, RegionFocus~\cite{luo2025visualscaling} reduces clutter through regional zooming, including in interactive web tasks, and Chain-of-Ground~\cite{li2025chainofground} iteratively refines predictions through reasoning and visual reference feedback. For reliability assessment, Tao \textit{et al.}~\cite{tao2025logitsharpness} derive the Peak Sharpness Score from coordinate-token distributions, while HyperClick~\cite{zhang2025hyperclick} calibrates confidence during training. Zoom Consistency~\cite{kim2026zoomconsistency} measures geometric agreement between coarse and refined predictions. UI-Zoomer~\cite{tang2026uizoomer} and AutoFocus~\cite{yao2026autofocus} use uncertainty to guide zooming or visual search, CANL~\cite{liu2026canl} uses coordinate-token confidence for test-time adaptation, and Kumar \textit{et al.}~\cite{kumar2026argus} benchmark uncertainty estimators across models and grounding datasets. For autoregressively generated coordinates, changes at different digit positions cause unequal spatial displacements, while continuation and termination decisions determine coordinate length. We therefore estimate structure-aware coordinate uncertainty from standard decoding by jointly modeling digit-position and coordinate-length uncertainty for pre-execution click-error detection.

%% file: sec/supp_experimental_setup.tex
\section{Additional Experimental Details}
\label{sec:supp_experimental_setup}

\subsection{Models and Benchmarks}
We evaluate three representative GUI agents of comparable model scale but with different training strategies. AgentCPM-GUI-8B~\cite{zhang2025agentcpmgui} combines grounding-aware pre-training, supervised fine-tuning on high-quality Chinese and English interaction trajectories, and reinforcement fine-tuning for mobile GUI interaction. MAI-UI-8B~\cite{zhou2025maiui} is a foundation GUI agent trained with large-scale navigation data and online reinforcement learning for real-world mobile interaction. UI-TARS-1.5-7B~\cite{qin2025uitars} is a native end-to-end GUI agent that integrates visual perception, explicit reasoning, and action generation.

The four benchmarks cover varied interface languages, application domains, and interaction contexts. CMGUI~\cite{xie2026secagent} evaluates interaction in Chinese mobile applications, while CAGUI~\cite{zhang2025agentcpmgui} provides Chinese application scenarios for GUI grounding and action prediction. AndroidControl~\cite{li2024androidcontrol} contains demonstrations of everyday Android tasks with both high-level task instructions and low-level step instructions; we use its high-level instruction setting (AC-High). GUIOdyssey~\cite{lu2025guiodyssey} focuses on multi-step navigation across applications.

\subsection{Generation and Scoring Settings}
At each interaction step, the agent generates a reasoning trace and a structured action conditioned on the user instruction, current screenshot, and available interaction history. Detection scores are computed from the generated response, token prediction distributions, and hidden representations, without using subsequent observations or execution feedback. All agents use a history window of three interaction steps. The decoding strategy, temperature, top-$p$, and maximum generation length follow the settings reported in each model's original paper. Unless otherwise specified, the coordinate-score parameters are set to $\alpha=1$ and $\lambda=0.7$ for all agents.

\subsection{Evaluation Cohorts and Score Fusion}
In the overall comparison, each individual signal is evaluated on predictions for which it is valid, while a fused score requires all constituent signals to be available. The three-factor ablation uses the common subset with all three signals valid for every variant, so removing a factor leaves the evaluation predictions unchanged. Its single-signal results can therefore differ from the corresponding overall results.

For fixed-weight fusion, $w_H$, $w_U$, and $w_C$ weight standardized reasoning uncertainty, coordinate uncertainty, and reasoning--action representation coupling, respectively. Table~\ref{tab:fixed_aggregation_weights} reports the agent-specific configurations, which remain unchanged across all four benchmarks and are not optimized separately for individual benchmarks. The weights reflect the signal profiles observed in Section~\ref{sec:main_detection_results}: coordinate uncertainty receives greater weight for AgentCPM-GUI and UI-TARS, whereas reasoning uncertainty receives greater weight for MAI-UI.

\begin{table}[!htbp]
\centering
\caption{Fixed weights used for multi-factor risk aggregation}
\label{tab:fixed_aggregation_weights}
\footnotesize
\scalebox{0.95}{%
\begin{tabular}{lccc}
\toprule
\textbf{Agent} & $w_H$ & $w_U$ & $w_C$ \\
\midrule
\makecell[l]{UI-TARS \\ AgentCPM-GUI}
    & 0.25 & 0.45 & 0.30 \\
\midrule
MAI-UI
    & 0.60 & 0.15 & 0.25 \\
\bottomrule
\end{tabular}
}
\end{table}

Logistic regression uses $z(H_{\mathrm{CoT}})$, $z(U_{\mathrm{coord}})$, and $z(C_{\mathrm{RA}})$ as its only input features. For in-domain evaluation, we use five-fold episode-grouped cross-validation: all interaction steps from one episode remain in the same fold, and feature standardization and model fitting use only the training folds. Held-out predictions are concatenated to compute the reported metrics, evaluating the learned combination on episodes excluded from fitting.

The two attention-based baselines are adapted from Visual Attention Ratio (VAR)~\cite{jiang2025devils}, which measures the attention assigned by a generated token to visual tokens. We apply it separately to reasoning tokens (VAR$_{\mathrm{CoT}}$) and coordinate-generation tokens (VAR$_{\mathrm{coord}}$). All reported macro-averages give equal weight to the four benchmarks.

%% file: sec/supp_experimental_analyses.tex
\section{Additional Experimental Analyses}
\label{sec:supp_experimental_analyses}

\subsection{Hyperparameter Sensitivity of Coordinate Uncertainty}
\label{sec:coordinate_parameter_sensitivity}
\begin{figure}[!htbp]
\centering
\includegraphics[width=\columnwidth]{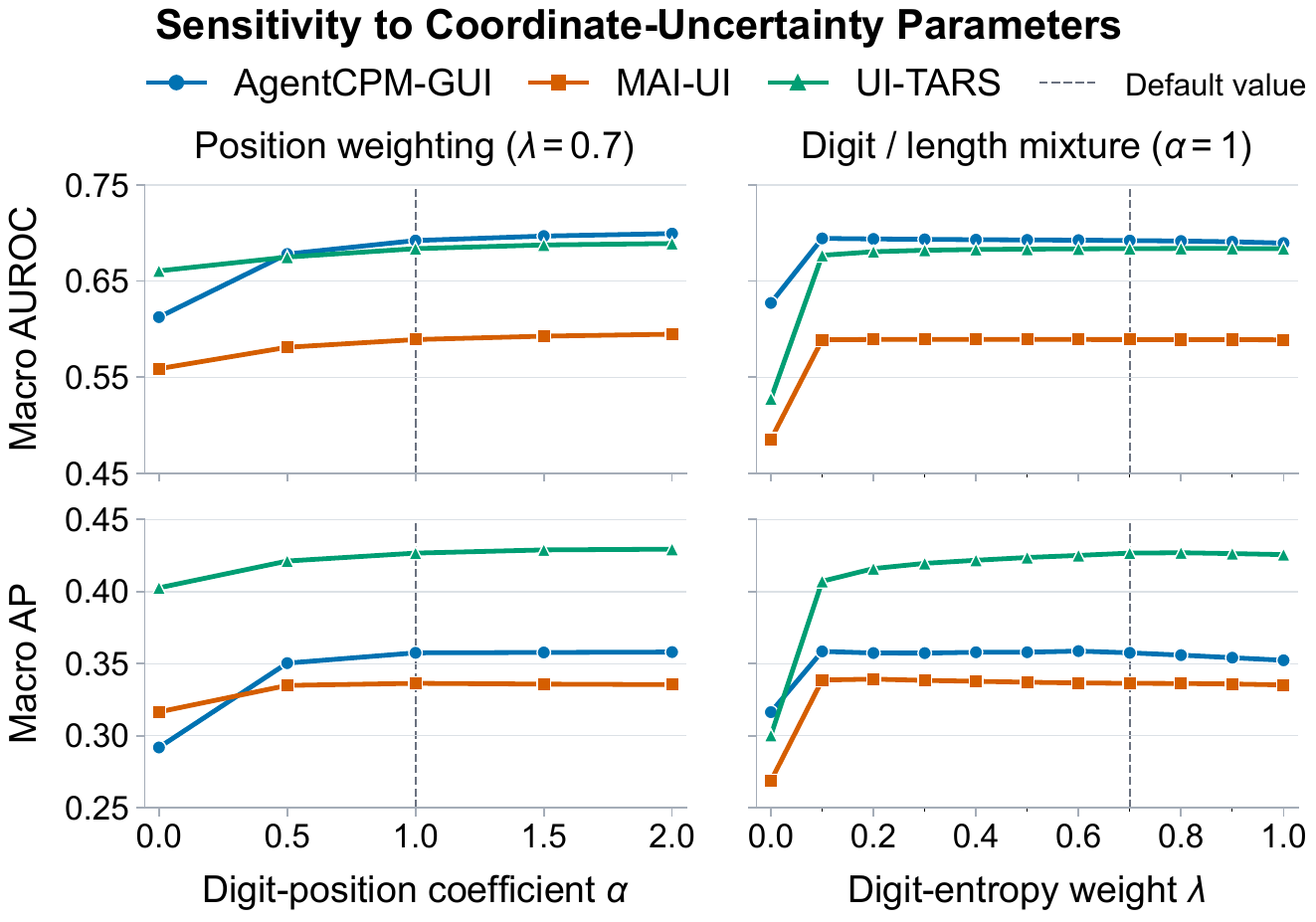}
\caption{Sensitivity to $\alpha$ (left) and $\lambda$ (right), measured by macro-average AUROC (top) and AP (bottom).}
\label{fig:parameter_sensitivity}
\end{figure}

We further examine the sensitivity of structure-aware coordinate uncertainty to its two key parameters. We vary the digit-position coefficient
$\alpha\in\{0,0.5,1,1.5,2\}$ while fixing $\lambda=0.7$, and vary the digit-entropy weight $\lambda\in\{0,0.1,\ldots,1\}$ while fixing $\alpha=1$. For each setting, $U_{\mathrm{coord}}$ is recomputed offline from the saved per-digit normalized entropies, decimal place values, and axis-level length uncertainties obtained during the main evaluation. All parameter settings are evaluated on the same set of click predictions with valid digit- and length-uncertainty components for each agent and benchmark; the predicted actions and correctness labels therefore remain
unchanged. Figure~\ref{fig:parameter_sensitivity} reports equal-weight macro-average AUROC and AP over the four benchmarks.

Figure~\ref{fig:parameter_sensitivity} shows that position weighting improves both metrics over uniform weighting, with most gains reached near the default setting and only small changes thereafter. This broad plateau supports the spatial distinction between digit positions and indicates limited sensitivity to the precise coefficient within that region. Including digit entropy substantially improves performance over length uncertainty alone, supporting its central diagnostic role. Once digit entropy is included, AUROC changes little across the tested weights. AP is also relatively stable for AgentCPM-GUI and MAI-UI, whereas UI-TARS benefits from larger digit-entropy weights before leveling off. These different responses show that overall error ordering and precision--recall performance need not favor the same balance. The defaults lie in stable regions, although the best plotted setting varies across agents and metrics.

%% file: sec/6_limitations.tex
\section{Limitations}
\label{sec:limitations}
Our study has two main limitations. First, the analyses are conducted on offline benchmark trajectories rather than in a fully interactive mobile environment. Although this setting enables controlled comparison across agents and benchmarks, it does not capture the downstream consequences of intervening on predicted actions during long-horizon execution. Future work could evaluate the proposed detector in an online mobile-agent environment. Second, GUI tasks often admit multiple valid actions, while existing benchmarks typically provide only limited reference annotations. Consequently, some semantically correct model decisions may be labeled as errors, introducing evaluation noise and potentially underestimating the actual detection performance. Richer multi-action annotations or execution-based correctness criteria would enable more faithful evaluation in future work.